%% file: arxiv.tex
\documentclass[acmtog,nonacm]{acmart}

\setcopyright{none}
\usepackage{booktabs}
\usepackage[ruled]{algorithm2e}
\usepackage{enumitem}
\usepackage{multirow}
\usepackage[normalem]{ulem}

\newcommand{\textbfl}[1]{\underline{\textbf{#1}}}
\newcommand{\textitl}[1]{\underline{\textit{#1}}}

\SetAlFnt{\small}
\SetAlCapFnt{\small}
\SetAlCapNameFnt{\small}
\SetAlCapHSkip{0pt}

\begin{document}

\title{SARe++: Appearance-Aware 3D Fragment Reassembly with Online Diffusion Reinforcement}

\author{Hanze Jia}
\authornote{Both authors contributed equally to this work.}
\email{hzjia@zju.edu.cn}
\orcid{0009-0008-5195-7829}
\affiliation{
    \institution{State Key Laboratory of CAD\&CG, Zhejiang University}
    \city{Hangzhou}
    \country{China}
}

\author{Chunshi Wang}
\authornotemark[1]
\email{chunshiwang@zju.edu.cn}
\affiliation{
    \institution{Zhejiang University}
    \city{Hangzhou}
    \country{China}
}

\author{Ziao Liu}
\email{liuziao@zju.edu.cn}
\affiliation{
    \institution{Department of Sports Science, Zhejiang University}
    \city{Hangzhou}
    \country{China}
}

\author{Feiyuan Qu}
\email{feiyuan_qu@zju.edu.cn}
\affiliation{
    \institution{Laboratory of Art and Archaeology Image, Zhejiang University}
    \city{Hangzhou}
    \country{China}
}

\author{Tan Tang}
\email{tangtan@zju.edu.cn}
\affiliation{
    \institution{Laboratory of Art and Archaeology Image, Zhejiang University}
    \city{Hangzhou}
    \country{China}
}

\author{Dazhen Deng}
\email{dengdazhen@zju.edu.cn}
\affiliation{
    \institution{Zhejiang University}
    \city{Hangzhou}
    \country{China}
}

\author{Yawei Luo}
\email{yaweiluo@zju.edu.cn}
\affiliation{
    \institution{Zhejiang University}
    \city{Hangzhou}
    \country{China}
}


\renewcommand{\shortauthors}{Jia et al.}



\begin{abstract}
Real-world fragment reassembly often requires both surface appearance and assembly-level structural feedback.
However, existing generative methods remain largely geometry-centric, leaving texture cues under-exploited.
They also suffer from a mismatch between training and evaluation, as local denoising or flow-matching objectives only indirectly reflect the quality of the final assembled object.
We present SARe++, an appearance-aware and reward-optimized framework for 3D fragment reassembly.
To address the lack of large-scale textured fragment data, we construct a geometry-preserving texture augmentation pipeline that adds surface appearance while preserving the original geometry, poses, and structural annotations.
We further introduce SARe-Tex, a query-aligned geometry-texture conditioning mechanism that extracts and fuses geometric and texture tokens at the same surface query locations, allowing appearance cues to directly condition a query-point rectified-flow generator.
To align generation with final reassembly quality, we propose Reassembly Reinforcement Fine-Tuning (RRF), a forward-process reinforcement strategy that scores complete candidate assemblies and uses assembly-level rewards to update flow-based reassembly generators.
Experiments show that SARe-Tex improves over geometry-only and multimodal baselines on augmented and native-texture datasets.
RRF further improves multiple flow-based reassembly backbones, and the full model achieves the best overall performance across diverse fragment reassembly settings.
These results demonstrate the complementary benefits of input-side appearance cues and output-side assembly feedback for robust 3D fragment reassembly.
\end{abstract}

\keywords{
    Multi-Part Assembly,
    Appearance-aware Reassembly,
    Rectified Flow,
    Reinforcement Fine-tuning
}

\begin{teaserfigure}
    \centering
    \includegraphics[width=\textwidth]{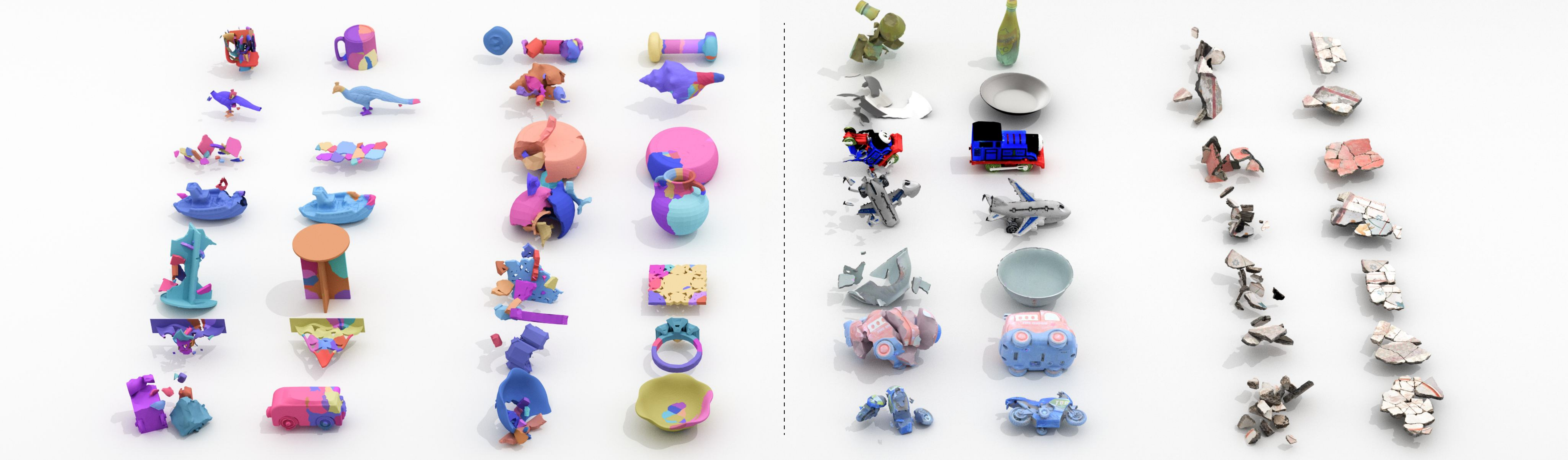}
    \caption{SARe++ combines query-aligned texture conditioning and reinforcement fine-tuning for 3D fragment reassembly.}
    \label{fig:teaser}
\end{teaserfigure}

\maketitle

\input{content/1_Introduction}
\input{content/2_Related_Works}
\input{content/3_Method}

\input{content/4_Experiments}
\input{content/5_Conclusion}

\bibliographystyle{ACM-Reference-Format}
\bibliography{sample-bibliography}

\input{content/6_Gallery}

\end{document}

%% file: content/1_Introduction.tex
\section{Introduction}
When reassembling broken ceramics, cultural artifacts, or everyday objects, humans typically rely on both geometric feedback and appearance cues. 
Geometric cues, such as fracture boundaries and spatial occupancy, provide evidence about whether a candidate placement is physically plausible.
However, geometry alone can be ambiguous when eroded fracture surfaces or symmetric fragments admit multiple seemingly feasible placements.
In such cases, appearance cues become critical.
Texture continuity provides fine-grained cues that help distinguish the correct assembly from geometrically plausible alternatives.~\cite{Multifeature2010tog,accident1}.

Recent learning-based methods for 3D fragment reassembly have evolved from traditional handcrafted geometric matching and global optimization~\cite{Funkhouser2011,Structure_From_Sherds,Huang2006Reassembling,Xu2015RobustSurface,Castaneda2011GlobalConsistency} to end-to-end pose prediction and diffusion-based generative reassembly frameworks~\cite{Lu2025SurveyAssembly}. 
These methods learn local shape features, cross-fragment relations, and global assembly distributions from fragment geometry, achieving substantial progress on standard reassembly benchmarks~\cite{FragmentDiff,GARF,RPF}. 
To improve physical and structural plausibility, several methods further introduce structural signals such as non-overlap constraints, verifiers, or structure-guided correction mechanisms~\cite{PuzzleFusionPP,jia2026sare}.
In parallel, recent efforts have begun to explore the role of texture in 3D fragment reassembly, showing that appearance information can provide useful complementary cues when geometric evidence is insufficient~\cite{islam2025em3rmultimodal3d,Tsesmelis2024RePAIR}.

%
Despite these advances, two limitations remain.
First, texture cues remain difficult to use at scale because most large-scale reassembly datasets are geometry-only.
Moreover, how to systematically integrate texture information into structure-aware generative reassembly remains insufficiently studied.
More importantly, there remains a mismatch between the training objectives of existing generative reassembly models and the final quality of an assembled result. 
Diffusion- or flow-based objectives typically learn local denoising or velocity regression, predicting the direction from a noisy state toward the ground-truth assembly~\cite{Scarpellini2024DiffAssemble,RPF}. 
While such objectives provide stable and dense supervision, they do not directly optimize whether the complete generated assembly is plausible. 
For fragment reassembly, the final quality often depends on assembly-level criteria, such as whether fragments are correctly joined, whether contact surfaces are plausible, and whether the result passes geometric verification~\cite{BreakingBad,Lu2025SurveyAssembly}.
These signals can usually be computed only after a complete candidate assembly is generated and rigid poses are recovered, and many of them are non-differentiable or difficult to optimize as standard supervised losses.
This calls for a training mechanism that feeds assembly-level quality back into the generator, rather than only using structural signals as local surrogate objectives or inference-time controls.

Motivated by these observations, we formulate 3D fragment reassembly as an appearance-conditioned structural generation problem. 
In this formulation, texture cues provide local evidence for resolving ambiguous fragment matches, while the quality of complete sampled assemblies is fed back to shape the generator's sampling behavior.
Specifically, we first build an RGB augmentation pipeline on top of existing geometric fragment datasets, producing textured fragment assets while preserving the original geometry, ground-truth poses, and structural annotations.
Based on this data, we use surface query points as shared anchors for geometry-texture fusion, where local geometric tokens and texture tokens are extracted at the same query locations and fused as conditioning for rectified-flow reassembly generation. 
We further introduce Reassembly Reinforcement Fine-Tuning (RRF), which samples multiple complete candidate assemblies for each object and computes group-wise relative rewards from training-time quality feedback. 
Unlike inference-time filtering or correction, RRF updates the rectified-flow generator itself, making contact-plausible and geometrically verifiable assemblies more likely under the learned sampling distribution.
Experiments show that our method achieves strong performance in both geometry-only and texture-augmented settings. 
RRF improves the rectified-flow generator by aligning training with assembly-level quality, while query-aligned texture cues provide additional gains for geometrically ambiguous cases.
In summary, our key contributions are:
\vspace{-1.3em}
\begin{itemize}[leftmargin=*]
    \item We construct a geometry-preserving texture augmentation pipeline that adds surface appearance to existing fragment datasets.
    \item  We introduce SARe-Tex, a query-aligned geometry-texture conditioning mechanism that fuses appearance and geometry at shared surface query locations.
    \item We propose Reassembly Reinforcement Fine-Tuning (RRF), a reinforcement post-training strategy that uses assembly-level rewards to improve flow-based reassembly generators.
    \item Experiments show that texture conditioning and RRF provide complementary gains across augmented, propagated, and real textured reassembly settings.
\end{itemize}

%% file: content/2_Related_Works.tex
\section{Related Work}
\subsection{3D Fragment Reassembly}
3D fragment reassembly aims to recover the rigid transformations of a collection of unordered, non-semantic fractured pieces and restore the original object. 
Early approaches mainly relied on handcrafted fracture descriptors, pairwise surface matching, and global optimization to enforce assembly consistency~\cite{Funkhouser2011,Structure_From_Sherds,Huang2006Reassembling,Xu2015RobustSurface,Castaneda2011GlobalConsistency}. 
With the emergence of large-scale synthetic fracture benchmarks, learning-based methods have shifted toward data-driven relation reasoning and pose prediction~\cite{BreakingBad}. 
For example, Jigsaw learns fracture-surface segmentation and multi-part matching, and then recovers globally consistent fragment poses through robust alignment~\cite{Lu2023Jigsaw}.
More recent methods formulate fragment reassembly as a generative process.
Diffusion and flow-based approaches model assembly as iterative denoising, either in the pose space or in a shared geometric space, and have achieved strong performance on standard geometry-based benchmarks~\cite{FragmentDiff,GARF,RPF,Scarpellini2024DiffAssemble,lee2024pmtr,Wu_2023_SE3,Qin2022Geometric,Huang2020GPA}.
To better align generated assemblies with physical and structural constraints, recent methods introduce additional verification, refinement, or regularization mechanisms. 
PuzzleFusion++ verifies and merges candidate pairwise alignments during iterative denoising~\cite{PuzzleFusionPP}; SARe uses predicted contact structure and geometric verification to refine uncertain regions~\cite{jia2026sare}; and E-M3RF penalizes interpenetration with a differentiable non-overlap loss~\cite{islam2025em3rmultimodal3d}. 
While effective, these signals mainly serve as inference-time controls or local surrogate objectives, rather than feeding the final quality of complete sampled assemblies back into the generator. 
Our RRF instead uses assembly-level rewards to directly fine-tune the rectified-flow generator toward structurally plausible complete reassemblies.

\subsection{Conditioned 3D Generation and Reassembly}
Recent 3D generative models increasingly rely on latent representations rather than raw points or voxels. 
For example, vecset~\cite{Zhang2023_3DShape2VecSet,ICLR2025LaGeM} represents shapes with sets of latent vectors, while recent models such as TRELLIS~\cite{TRELLIS} and Hunyuan3D~\cite{Zhao2025Hunyuan3D2} further organize geometry and appearance into structured tokens or latents for scalable generation and texture synthesis. 
These works suggest that localized 3D tokens can serve as an effective interface for conditioning generation with geometric and visual information.
However, most multimodal 3D generation methods aim to synthesize complete assets or generate textures for complete objects. 
Fragment reassembly imposes a different requirement: the original fragment geometry, ground-truth poses, and contact structure should remain unchanged, while appearance should only provide auxiliary evidence for matching and structural generation~\cite{Zhao2025Assembler, LiCraftsMan3D2025CVPR}. 
In reassembly, Jigsaw++ explores complete-shape priors to stabilize reconstruction, but such priors are not always available or reliable for general fractured objects~\cite{JigsawPP}. 
E-M3RF shows that RGB cues can improve reassembly when colored point clouds are available~\cite{islam2025em3rmultimodal3d}. 
However, large-scale RGB-textured fragment reassembly data remain scarce: geometry-focused datasets such as Breaking Bad and Fantastic Breaks provide reliable pose supervision but little aligned texture, while real texture-rich datasets such as RePAIR are limited in scale~\cite{lamb2023fantastic,Tsesmelis2024RePAIR}. 
This motivates our geometry-preserving RGB augmentation, which synthesizes and bakes texture onto existing fragment meshes while preserving their poses and structural annotations.

\subsection{Reward-Guided Optimization of Diffusion Models}

Reward-guided optimization has been widely studied for diffusion models~\cite{ICLR2024_13e8be77,D3PO}. 
DDPO and DPOK formulate diffusion generation as a sequential decision process and use policy-gradient-style RL to optimize image-level rewards~\cite{RL4diffICLR,NEURIPS2023DPOK},
while Diffusion-DPO adapts preference optimization to diffusion models using pairwise preference data~\cite{wallace2023DiffusionDPO}.
Recent methods such as FlowGRPO and DanceGRPO extend group-relative policy optimization to diffusion and rectified-flow visual generation~\cite{xue2025dancegrpo,flowGRPO}, and DiffusionNFT further incorporates positive and negative reward signals into a forward-process flow-matching objective~\cite{zheng2025diffusionnft}. 
These works show that rewards computed from completely generated samples can reshape a generator's sampling behavior, rather than merely filter generated outputs.
Reward-conditioned generative policies have also been explored in embodied manipulation and robot assembly tasks, where diffusion models represent action or trajectory distributions and rewards guide sequential behaviors~\cite{Diffusionpolicy,wang2023diffusionql,BlocksAssemble}.  
Different from reverse-process policy-gradient methods, our RRF performs reinforcement-style post-training through a forward-process objective on sampled complete assemblies.
We therefore use assembly-level rewards that measure pose, shape, contact, and geometric plausibility to fine-tune a rectified-flow generator toward structurally plausible fragment assemblies.

%% file: content/3_Method.tex
\section{Method}
\begin{figure*}[t]
  \centering
  \includegraphics[width=0.99\textwidth]{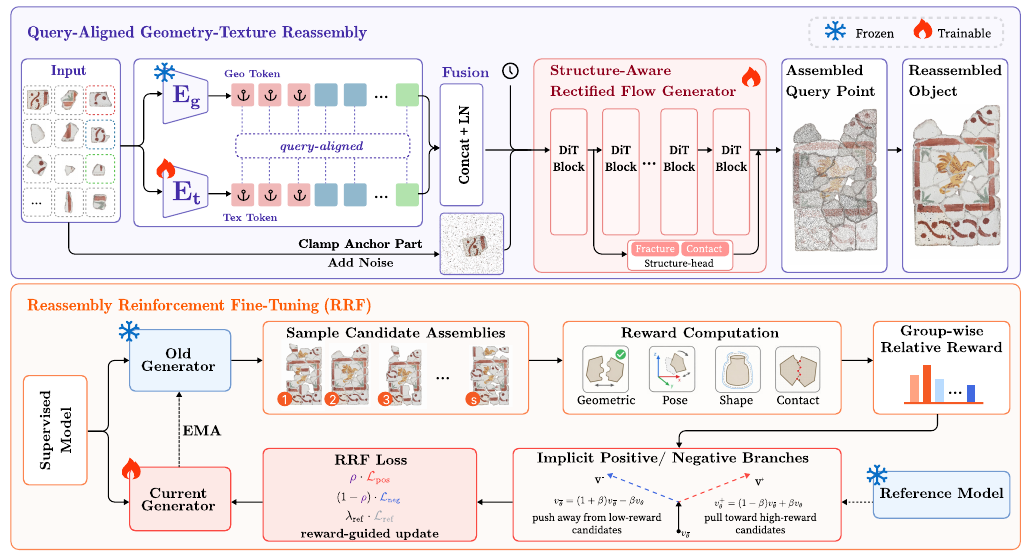}
  \caption{
  Overview of SARe++, consisting of query-aligned geometry-texture reassembly and reassembly reinforcement fine-tuning.
  }
  \Description[Overview of SARe++ pipeline]{
  Overview of SARe++, consisting of query-aligned geometry-texture reassembly and reassembly reinforcement fine-tuning.
  }
  \label{fig:overview}
\end{figure*}

SARe++ extends a query-point rectified-flow reassembly backbone with appearance conditioning and reward optimization.
It consists of geometry-preserving texture augmentation (Sec.~3.2), query-aligned geometry-texture conditioning (Sec.~3.3), and Reassembly Reinforcement Fine-Tuning (Sec.~3.4), as shown in Fig.~\ref{fig:overview}.
\subsection{Preliminaries}
Given a fractured object with $K$ fragments, we denote the input point set of the $i$-th fragment as
$P_i^{\mathrm{in}}=\{x^{\mathrm{in}}_{i,n}\in\mathbb{R}^3\}_{n=1}^{N_i}$.
The goal of 3D fragment reassembly is to estimate a rigid transformation
$\hat{T}_i=(\hat{R}_i,\hat{t}_i)\in SE(3)$ for each fragment, such that it matches the ground-truth transformation
$T_i^\ast=(R_i^\ast,t_i^\ast)$ that maps the input fragment into a common assembled object frame:
\begin{equation}
P_i^\ast=T_i^\ast(P_i^{\mathrm{in}})
=
\{R_i^\ast x+t_i^\ast \mid x\in P_i^{\mathrm{in}}\},
\qquad
X^\ast=\bigcup_{i=1}^{K}P_i^\ast .
\end{equation}
We also assume structural annotations from the training data, including an inter-fragment contact graph $A\in\{0,1\}^{K\times K}$ and point-level fracture-region labels
$F_i=\{f_{i,n}\in\{0,1\}\}_{n=1}^{N_i}.$
Here, $A_{ij}=1$ indicates that fragments $i$ and $j$ are adjacent in the ground-truth assembly, and $f_{i,n}=1$ indicates that point $x^{\mathrm{in}}_{i,n}$ lies on a fracture region.

Our framework builds on the query-point rectified-flow formulation of SARe~\cite{jia2026sare}. 
For each fragment, a set of surface query points 
$Q_i^{\mathrm{in}}=\{q_{i,m}^{\mathrm{in}}\}_{m=1}^{M_i}$
is sampled from $P_i^{\mathrm{in}}$, with a total query budget $M=\sum_i M_i$. 
The corresponding clean assembled query point is obtained by applying the ground-truth transformation:
\begin{equation}
x_{0,i,m}=T_i^\ast(q_{i,m}^{\mathrm{in}})
=R_i^\ast q_{i,m}^{\mathrm{in}}+t_i^\ast .
\end{equation}
Stacking all $x_{0,i,m}$ gives the rectified-flow clean state
$x_0\in\mathbb{R}^{M\times 3}$.

The geometry-only backbone conditions the generator on query-aligned geometric features, denoted as $\mathcal{C}^g$.
Let $x_1\sim\mathcal{N}(0,I)\in\mathbb{R}^{M\times 3}$ denote Gaussian noise and $t\sim\mathcal{U}(0,1)$.
The rectified-flow interpolation is
\begin{equation}
x_t=(1-t)x_0+t x_1,\qquad v_t=x_1-x_0.
\end{equation}
A DiT-style transformer, denoted as $G_\theta$, predicts the velocity field 
$v_\theta(x_t,t\mid \mathcal{C}^g)$
and is trained with the flow-matching loss
\begin{equation}
\mathcal{L}_{\mathrm{rf}}
=
\mathbb{E}\left[\|v_\theta(x_t,t\mid \mathcal{C}^g)-v_t\|_2^2\right].
\end{equation}

At inference, the learned flow samples assembled query positions $\hat{x}_0$ in the object frame, and the fragment poses $\{\hat{T}_i\}_{i=1}^{K}$ are recovered by rigidly aligning each fragment's input query points $Q_i^{\mathrm{in}}$ to their generated assembled positions.
Overall, this SARe-style structure-aware rectified-flow generator, with intermediate fracture-region and contact-graph supervision, serves as our reassembly backbone.

\subsection{Geometry-Preserving Texture Augmentation}
Most large-scale fragment reassembly datasets are geometry-only, limiting appearance-aware training~\cite{BreakingBad,lamb2023fantastic,GARF}.
We therefore construct a geometry-preserving texture augmentation pipeline that adds surface appearance while keeping the original geometry, poses, contact graph, and fracture-region labels unchanged.

We obtain appearance from two sources.
For fractures derived from textured source meshes, we propagate the original texture to the fractured fragments.
For geometry-only datasets, we first render fragments in their ground-truth assembled configuration as white-matte reference views, use an image-editing model to synthesize appearance while preserving silhouette and viewpoint, and then bake the generated appearance back to the original fragment meshes through a TRELLIS-assisted multi-view texture-baking pipeline~\cite{TRELLIS}.
After baking, RGB values are sampled at the same dense surface points used by the reassembly model, producing aligned observations $Y_i=\{y_{i,n}\in[0,1]^3\}_{n=1}^{N_i}$.
An overview of this process is shown in Fig.~\ref{fig:data_pipeline}.

\subsection{Query-Aligned Geometry-Texture Conditioning}

Given the aligned RGB observations $Y_i$ constructed in Sec.~3.2, we introduce a query-aligned conditioning mechanism to inject texture cues into the reassembly generator.
For each input fragment $P_i^{\mathrm{in}}$, we reuse the surface query points
$Q_i^{\mathrm{in}}=\{q_{i,m}^{\mathrm{in}}\}_{m=1}^{M_i}$
defined in Sec.~3.1.
Since $Y_i$ is attached to the same dense surface samples as $P_i^{\mathrm{in}}$, each query point has an aligned RGB observation.

At each query location $q_{i,m}^{\mathrm{in}}$, the geometry encoder $E_g$ extracts a local geometry token.
Using the same query location, the texture encoder $E_t$ extracts an aligned texture token
\begin{equation}
\begin{aligned}
z^g_{i,m} &= E_g(P_i^{\mathrm{in}};q_{i,m}^{\mathrm{in}}),\\
z^t_{i,m} &= E_t(P_i^{\mathrm{in}},Y_i;q_{i,m}^{\mathrm{in}}).
\end{aligned}
\end{equation}
This query-aligned design ensures that $z^g_{i,m}$ and $z^t_{i,m}$ describe the same physical surface region. 
Different from directly concatenating raw RGB values to point coordinates, $z^t_{i,m}$ is a query-conditioned texture latent extracted from the dense textured surface.

The aligned geometry and texture tokens are fused before being passed to the generator:
\begin{equation}
z_{i,m}
=
\phi_{\mathrm{fuse}}
\left(
[
\mathrm{LN}(z^g_{i,m});
\mathrm{LN}(z^t_{i,m})
]
\right),
\end{equation}
where $\mathrm{LN}(\cdot)$ denotes layer normalization and $\phi_{\mathrm{fuse}}$ projects the concatenated features back to the geometry-token dimension.
We initialize $\phi_{\mathrm{fuse}}$ to preserve the geometry token, introducing texture as a residual cue during training.

Finally, the fused token is combined with the query coordinate and normal to form the conditioning token:
\begin{equation}
c_{i,m}
=
\phi_c
\left(
[
z_{i,m};
\gamma(q^{\mathrm{in}}_{i,m});
\gamma(n^{\mathrm{in}}_{i,m})
]
\right)
+
e_i,
\end{equation}
where $\gamma(\cdot)$ is positional encoding, $n^{\mathrm{in}}_{i,m}$ is the input normal, and $e_i$ is the fragment identity embedding. 
The resulting tokens form the geometry-texture conditioning set $\mathcal{C}=\{c_{i,m}\}$ for the generator.

\subsection{Reassembly Reward Fine-Tuning}
The supervised rectified-flow objective trains the generator to predict local denoising directions, but it does not directly optimize the quality of complete sampled assemblies.
Inspired by forward-process reinforcement for diffusion models~\cite{zheng2025diffusionnft}, we introduce Reassembly Reinforcement Fine-Tuning (RRF), a post-training stage that feeds assembly-level rewards from complete assemblies back into the reassembly generator.
During RRF, we maintain an EMA old generator $G_{\bar{\theta}}$ for candidate sampling and a frozen supervised generator $G_{\mathrm{ref}}$ for reference regularization.

For each training object, $G_{\bar{\theta}}$ samples $S$ complete candidate assemblies
$\{\tilde{x}^{(s)}_0\}_{s=1}^{S}$, where $\tilde{x}^{(s)}_0\in\mathbb{R}^{M\times 3}$ denotes the generated assembled query points of the $s$-th candidate.
After recovering fragment poses by rigid alignment, we evaluate each complete assembly with a scalar reward:
\begin{equation}
R^{(s)}
=
w_p r_{\mathrm{pose}}^{(s)}
+
w_s r_{\mathrm{shape}}^{(s)}
+
w_c r_{\mathrm{contact}}^{(s)}
+
w_v r_{\mathrm{verify}}^{(s)} ,
\end{equation}
where the terms measure pose accuracy, shape consistency, contact quality, and geometric verifiability, respectively.
Detailed definitions are provided in the supplementary material.
These rewards are used only during post-training; inference does not require ground-truth poses or reward evaluation.
To compare candidates within the same object, we normalize their rewards into an optimality weight:
\begin{equation}
\rho^{(s)}
=
\frac{1}{2}
+
\frac{1}{2}
\mathrm{clip}
\left(
\frac{R^{(s)}-\mu_R}{\sigma_R+\epsilon_R},
-1,1
\right),
\end{equation}
where $\mu_R$ and $\sigma_R$ are the mean and standard deviation of rewards within the group, and $\epsilon_R$ is a small constant for numerical stability.

Each candidate $\tilde{x}^{(s)}_0$ is detached and noised through the forward rectified-flow process:
\begin{equation}
x_t=(1-t)\tilde{x}^{(s)}_0+t\epsilon,\qquad \epsilon\sim\mathcal{N}(0,I).
\end{equation}
Let $v_\theta$, $v_{\bar{\theta}}$, and $v_{\mathrm{ref}}$ denote the velocity predictions of the current, old, and reference generators at $(x_t,t,\mathcal{C})$.
Following DiffusionNFT~\cite{zheng2025diffusionnft}, we define implicit positive and negative branches:
\begin{equation}
v^+_\theta=(1-\beta)v_{\bar{\theta}}+\beta v_\theta,
\qquad
v^-_\theta=(1+\beta)v_{\bar{\theta}}-\beta v_\theta .
\end{equation}
With $\Pi_t(v)=x_t-tv$ denoting the clean prediction under the rectified-flow parameterization, the RRF objective is
\begin{equation}
\begin{split}
\mathcal{L}_{\mathrm{RRF}}
&=
\mathbb{E}_{s,t,\epsilon}
\big[
\rho^{(s)}
\left\|
\Pi_t(v^+_\theta)-\tilde{x}^{(s)}_0
\right\|_2^2\\
&+
(1-\rho^{(s)})
\left\|
\Pi_t(v^-_\theta)-\tilde{x}^{(s)}_0
\right\|_2^2  \\
&+
\lambda_{\mathrm{ref}}
\left\|
v_\theta-v_{\mathrm{ref}}
\right\|_2^2
\big]
\end{split}
\end{equation}
where $v_{\mathrm{ref}}$ is the frozen supervised generator prediction and $\lambda_{\mathrm{ref}}$ controls the strength of reference regularization.
After each optimization update, $G_{\bar{\theta}}$ is updated as an exponential moving average of the current generator.

%% file: content/4_Experiments.tex
\section{Experiments}

\begin{figure*}[t]
  \centering
  \includegraphics[width=0.99\textwidth]{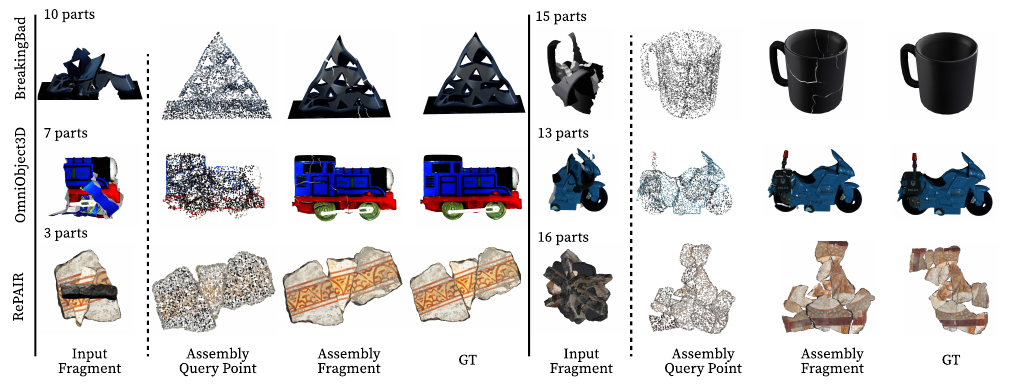}
\caption{
Qualitative results across three datasets with varying fragment counts.
Given fragmented inputs, SARe++ first denoises assembled query points in the object frame and then recovers fragment rigid poses to reconstruct the final assembly.
}
  \label{fig:result}
\end{figure*}

\subsection{Implementation Details}
Our backbone follows the SARe-style rectified-flow generator.
We use a total query budget of $M=5120$ per object, allocated to fragments according to surface area. 
Geometry tokens are extracted with a frozen ShapeVAE encoder~\cite{Zhao2025Hunyuan3D2}, and texture tokens are extracted at the same query locations using TriPoSG VAE encoder~\cite{li2025triposg}. 
We first train the supervised generator for 100 epochs with the rectified-flow loss and structural prediction losses, using AdamW with a learning rate of $1\times10^{-4}$ on 4 NVIDIA RTX 4090 GPUs. 
At inference, we use 50-step Euler sampling to generate assembled query points and recover fragment poses by rigid alignment. 
For RRF, we initialize from the supervised checkpoint and fine-tune for 20 epochs on objects with $K\geq15$ fragments, where large-fragment cases exhibit stronger assembly ambiguity. 
For each object, we sample $8$ candidate assemblies with an EMA old generator and optimize the assembly-level reward objective with reference regularization. 
Reward definitions and additional hyperparameters, including reward weights and RRF coefficients, are provided in the supplementary material.

\subsection{Datasets and Evaluation Metrics}
\textbf{Datasets.}
We construct and evaluate data from five fragment reassembly sources covering CAD-based synthetic fractures, scanned objects with synthetic or real fractures, and texture-rich real-world fragments.
For Breaking Bad~\cite{BreakingBad}, we use both the Everyday and Artifact subsets under the harder non-volume-constrained setting.
For Breaking Bad, Fantastic Breaks~\cite{lamb2023fantastic}, and FRACTURA~\cite{GARF}, which do not provide aligned surface appearance for training appearance-aware models, we apply our geometry-preserving texture augmentation pipeline to construct RGB observations while keeping the original geometry, poses, and structural annotations unchanged.
For OmniObject3D-based fractures~\cite{wu2023omniobject3d,jia2026sare}, we directly propagate the texture from the original textured source meshes to the fractured fragments.
For RePAIR~\cite{Tsesmelis2024RePAIR}, which provides textured real-world scanned fragments, we use its native appearance observations directly.
We report Everyday, Artifact, OmniObject3D, and RePAIR in the main paper, with Fantastic Breaks and FRACTURA in the supplementary material.

\textbf{Evaluation Metrics.}
We evaluate both pose recovery accuracy and final assembly quality.
Following prior reassembly benchmarks, we report rotation RMSE, denoted as $\mathrm{RMSE}(R)$, in degrees, and translation RMSE, denoted as $\mathrm{RMSE}(T)$, in units of $\times 10^{-2}$, computed between the predicted and ground-truth fragment poses~\cite{BreakingBad}.
We also report Part Accuracy (PA) in percentage, which measures the fraction of fragments whose per-fragment Chamfer Distance to the ground-truth placement is below $0.01$.
Finally, we report object-level Chamfer Distance (CD), in units of $\times 10^{-3}$, to measure the geometric discrepancy between the complete predicted assembly and the ground-truth object.
Unless otherwise specified, all quantitative tables use these units.

\subsection{Baseline Methods}
We compare with recent representative flow-based geometry-only reassembly methods, including GARF~\cite{GARF}, RPF~\cite{RPF}, and SARe~\cite{jia2026sare}, as well as the appearance-aware method E-M3RF~\cite{islam2025em3rmultimodal3d}.
SARe is the closest baseline to our framework; we report both SARe-Gen and SARe-Refine, where SARe-Gen denotes the first-pass query-point rectified-flow generator, and SARe-Refine denotes the refinement version that uses verified contact structures to constrain a second inference pass.
E-M3RF serves as the RGB-based multimodal baseline.
To verify that RRF generalizes beyond SARe, we adapt it to GARF, RPF, and SARe following each method's native flow parameterization.
For GARF, which generates fragment poses in $SE(3)$, we treat sampled poses as clean candidates and apply RRF to its pose-space vector fields.
For RPF and SARe, we apply RRF in their respective rectified-flow generation spaces.
All RRF variants share the same candidate sampling, group-wise reward normalization, and reference regularized fine-tuning procedure.

We adopt a challenging non-volume-constrained setting with a unified configuration supporting up to $K\leq50$ fragments per object.
This setting follows the large-fragment protocol used by SARe and contains many objects with more than 20 fragments.
For the reported comparisons, we retrain GARF, RPF, E-M3RF, and the corresponding RRF-adapted variants under this unified configuration.

\input{table/tex-table}
\input{table/RRF-Table}

\input{table/abl-tex}
\input{table/token-count}

\subsection{Results}
\subsubsection{Effectiveness of texture conditioning.}
Table~\ref{tab:rgb_effectiveness} evaluates whether appearance cues can improve fragment reassembly.
Compared with the geometry-only SARe-Gen backbone, SARe-Tex consistently improves all reported metrics across the four datasets.
On Everyday and Artifact, where RGB observations are produced by our geometry-preserving texture augmentation pipeline, SARe-Tex improves PA from 94.98\% to 96.03\% and from 95.05\% to 95.62\%, respectively, while also reducing CD and pose errors.
This indicates that the synthesized surface appearance provides complementary cues without changing the original geometry or structural supervision.
The gains are more pronounced on datasets with propagated or native texture.
On OmniObject3D, SARe-Tex improves PA from 95.22\% to 97.72\% and reduces CD from 0.40 to 0.23.
On RePAIR, SARe-Tex substantially improves PA from 24.68\% to 66.89\% and reduces CD from 22.36 to 6.85.
Compared with E-M3RF, SARe-Tex achieves better results on all reported metrics, suggesting that anchoring geometry-texture fusion at the same surface query locations provides localized appearance evidence more directly aligned with the reassembly generator.

\subsubsection{Effectiveness of RRF.}
Table~\ref{tab:rrf_effectiveness} evaluates whether assembly-level reinforcement fine-tuning can improve flow-based reassembly generators.
Compared with their original versions, both GARF+\\RRF and RPF+RRF consistently improve PA, CD, and pose errors across Everyday, Artifact, and OmniObject3D.
This indicates that RRF is not tied to a specific SARe-style backbone, but can be adapted to different flow-based reassembly formulations.
On our query-point generator, SARe-Gen+RRF further improves over SARe-Gen on all three datasets, increasing PA from 94.98\% to 96.02\% on Everyday, from 95.05\% to 95.92\% on Artifact, and from 95.22\% to 97.30\% on OmniObject3D.
It also achieves lower pose errors than SARe-Refine, showing that directly fine-tuning the generator with assembly-level rewards can be more effective than relying only on inference-time structural refinement.
Finally, combining RRF with query-aligned texture conditioning yields the full SARe-Tex+RRF model.
Compared with SARe-Gen+RRF, SARe-Tex+RRF further improves all reported metrics on the three datasets, showing that input-side appearance cues and output-side assembly-level feedback provide complementary benefits.

\subsubsection{Texture alignment ablation.}
To verify whether the improvement comes from meaningful appearance cues rather than merely adding a texture branch, we compare aligned texture with two controls: zeroing out the texture tokens while keeping the SARe-Tex architecture unchanged.
As shown in Table~\ref{tab:texture_ablation}, the model can still operate without texture input, especially on OmniObject3D, indicating that geometry remains a stable reassembly basis when appearance is unavailable.
Aligned texture improves PA and CD on both datasets, with particularly large gains on RePAIR where native scan textures provide strong complementary matching cues.
In contrast, random texture performs worse than zeroing out texture tokens.
These results confirm that the benefit comes from correctly aligned appearance observations at the same surface query locations.

\subsubsection{Inference-time query budget scaling.}
Table~\ref{tab:query_scaling} evaluates whether the query budget can be changed at inference time without retraining.
Although the model is trained with $M=5120$, increasing the budget to $M=10240$ improves PA from 88.72\% to 89.53\% on hard cases with $K>15$, while reducing $M$ leads to clear degradation.
This shows that the query-aligned token interface supports inference-time scaling: denser surface queries improve difficult assemblies, but require longer inference.
In all settings, each fragment is assigned at least 20 query tokens, and the average token count of the smallest fragment increases with the total budget.

\subsubsection{Qualitative results.}
Fig.~\ref{fig:repair_gallery} shows qualitative comparisons on RePAIR, where fragments are heavily worn and texture information is often crucial for resolving ambiguous fragment correspondences.
SARe-Tex better preserves texture continuity than E-M3RF, and SARe-Tex+RRF further improves assembly consistency as the fragment count increases.
Nevertheless, RePAIR remains challenging when texture is discontinuous, severely damaged, or missing, where all methods may still produce incomplete assemblies.

Fig.~\ref{fig:gallery_all} compares GARF, RPF, SARe, and SARe-Tex+RRF on Breaking Bad, OmniObject3D, and FRACTURA.
On these datasets, geometric cues are generally more reliable than in RePAIR, and SARe-Tex+RRF produces more complete and structurally consistent assemblies.
The results also illustrate the effect of RRF in reducing implausible contacts and improving large-fragment reconstructions.

\subsection{Limitations and Future Work}
Although SARe++ improves both texture-aware and reward-optimized reassembly, several limitations remain.
First, our appearance augmentation relies on image editing and texture baking; when the synthesized appearance is discontinuous or inconsistent across views, the resulting texture cues may still be unreliable.
Second, real scanned fragments such as RePAIR can contain severe edge erosion, missing surface regions, and discontinuous patterns, making both geometric alignment and texture matching difficult.
Future work will explore more suitable textured fragment dataset construction, more robust multi-view texture generation, adaptive query-budget allocation, and reward designs that better handle challenging cases with missing, eroded, or extraneous fragments.

%% file: table/tex-table.tex
\begin{table}[t]
\centering
\scriptsize
\setlength{\tabcolsep}{2.4pt}
\renewcommand{\arraystretch}{1.12}
\caption{
Effectiveness of query-aligned texture conditioning.
All methods use geometric input; RGB indicates whether appearance observations are used.
PA is reported in \%, CD in $\times 10^{-3}$, rotation RMSE $R$ in degrees, and translation RMSE $T$ in $\times 10^{-2}$.
}
\label{tab:rgb_effectiveness}
\resizebox{\columnwidth}{!}{
\begin{tabular}{llcrrrr}
\toprule
Dataset & Method & RGB & PA$\uparrow$ & CD$\downarrow$ & RMSE(R)$\downarrow$ & RMSE(T)$\downarrow$ \\

\midrule
\multirow{3}{*}{Everyday}
& SARe-Gen & -- & 94.98 & 0.63 & 13.89 & 2.18 \\
& E-M3RF & \checkmark & 72.18 & 6.86 & 35.40 & 9.57 \\
& SARe-Tex & \checkmark & \textbf{96.03} & \textbf{0.61} & \textbf{11.10} & \textbf{1.52} \\
\midrule

\multirow{3}{*}{Artifact}
& SARe-Gen & -- & 95.05 & 0.59 & 10.25 & 1.76 \\
& E-M3RF & \checkmark & 70.99 & 7.01 & 38.57 & 14.12 \\
& SARe-Tex & \checkmark & \textbf{95.62} & \textbf{0.56} & \textbf{9.12} & \textbf{1.51} \\
\midrule

\multirow{3}{*}{OmniObject3D}
& SARe-Gen & -- & 95.22 & 0.40 & 10.05 & 1.05 \\
& E-M3RF & \checkmark & 73.35 & 6.35 & 34.55 & 10.62 \\
& SARe-Tex & \checkmark & \textbf{97.72} & \textbf{0.23} & \textbf{7.67} & \textbf{0.72} \\

\midrule
\multirow{3}{*}{RePAIR}
& SARe-Gen & -- & 24.68 & 22.36 & 56.28 & 28.79 \\
& E-M3RF & \checkmark & 35.91 & 16.27 & 37.91 & 27.93 \\
& SARe-Tex & \checkmark & \textbf{66.89} & \textbf{6.85} & \textbf{34.86} & \textbf{12.41} \\

\bottomrule
\end{tabular}
}
\end{table}

%% file: table/RRF-Table.tex
\begin{table*}[t]
\centering
\scriptsize
\setlength{\tabcolsep}{2.5pt}
\renewcommand{\arraystretch}{1.18}
\caption{Effectiveness of Reassembly Reinforcement Fine-Tuning.}
\label{tab:rrf_effectiveness}
\resizebox{\textwidth}{!}{
\begin{tabular}{lcccccccccccc}
\toprule
& \multicolumn{4}{c}{Everyday} 
& \multicolumn{4}{c}{Artifact}
& \multicolumn{4}{c}{OmniObject3D} \\
\cmidrule(lr){2-5}
\cmidrule(lr){6-9}
\cmidrule(lr){10-13}
Method 
& PA$\uparrow$ & CD$\downarrow$ & RMSE$(R)\downarrow$ & RMSE$(T)\downarrow$
& PA$\uparrow$ & CD$\downarrow$ & RMSE$(R)\downarrow$ & RMSE$(T)\downarrow$
& PA$\uparrow$ & CD$\downarrow$ & RMSE$(R)\downarrow$ & RMSE$(T)\downarrow$ \\
\midrule

GARF
& 81.46 & 1.28 & 21.04 & 4.57
& 80.05 & 2.16 & 20.81 & 5.10
& 80.12 & 1.32 & 22.54 & 5.37 \\

\textitl{GARF+RRF}
& \textitl{84.05} & \textitl{1.18}  & \textitl{19.72}  &\textitl{4.29}
& \textitl{82.70} & \textitl{1.98} &  \textitl{19.54} & \textitl{4.82}
& \textitl{84.42} & \textitl{1.22} & \textitl{21.15} &  \textitl{5.05} \\

\midrule

RPF
& 83.07 & 0.96 & 22.35 & 4.06
& 84.92 & 1.06 & 27.57 & 4.62
& 82.32 & 1.35 & 20.06 & 4.33 \\

\textitl{RPF+RRF}
& \textitl{86.24} & \textitl{0.88} & \textitl{20.61} & \textitl{3.78}
& \textitl{87.15} & \textitl{0.98} & \textitl{25.80} & \textitl{4.35}
& \textitl{87.68} & \textitl{1.25} & \textitl{18.92} & \textitl{4.06} \\

\midrule

SARe-Gen
& 94.98 & 0.63 & 13.89 & 2.18
& 95.05 & 0.59 & 10.25 & 1.76
& 95.22 & 0.40 & 10.05 & 1.05 \\

SARe-Refine
& 95.60 & 0.64 & 13.44 & 2.10
& 95.70 & 0.59 & 10.22 & 1.76
& 96.23 & 0.38 & 9.86 & 1.06 \\

\textbf{SARe-Gen+RRF}
& \textbf{96.02} & \textbf{0.61} & \textbf{11.05} & \textbf{1.48}
& \textbf{95.92} & \textbf{0.54} & \textbf{9.48} & \textbf{1.66}
& \textbf{97.30} & \textbf{0.26} & \textbf{7.94} & \textbf{0.78} \\

\textbfl{SARe-Tex+RRF}
& \textbfl{96.69} & \textbfl{0.35} & \textbfl{9.85} & \textbfl{1.28}
& \textbfl{96.23} & \textbfl{0.50} & \textbfl{8.49} & \textbfl{1.39}
& \textbfl{98.82} & \textbfl{0.21} & \textbfl{6.64} & \textbfl{0.56} \\

\bottomrule
\end{tabular}
}
\end{table*}

%% file: table/abl-tex.tex
\begin{table}[t]
\centering
\tiny
\setlength{\tabcolsep}{1.6pt}
\renewcommand{\arraystretch}{0.95}
\caption{
Texture alignment ablation. PA/CD are reported in \%/$\times10^{-3}$.
}
\label{tab:texture_ablation}
\resizebox{0.75\columnwidth}{!}{
\begin{tabular}{lcccc}
\toprule
& \multicolumn{2}{c}{OmniObject3D} 
& \multicolumn{2}{c}{RePAIR} \\
\cmidrule(lr){2-3}
\cmidrule(lr){4-5}
Variant 
& PA$\uparrow$ & CD$\downarrow$
& PA$\uparrow$ & CD$\downarrow$ \\
\midrule
w/o tex.
& 95.14 & 0.40
& 26.70 & 22.85 \\
Rand. tex.
& 95.02 & 0.41
& 24.70 & 23.31 \\
Aligned tex.
& \textbf{97.72} & \textbf{0.23}
& \textbf{66.89} & \textbf{6.85} \\
\bottomrule
\end{tabular}
}
\end{table}

%% file: table/token-count.tex
\begin{table}[t]
\centering
\tiny
\setlength{\tabcolsep}{2.0pt}
\renewcommand{\arraystretch}{0.95}
\caption{
Query budget scaling on hard cases ($K>15$). 
The model is trained with $M=5120$, and each fragment receives at least 20 tokens.
}
\label{tab:query_scaling}
\resizebox{0.75\columnwidth}{!}{
\begin{tabular}{lcccc}
\toprule
$M$ & Min. avg. $M_i$ & PA$\uparrow$ & CD$\downarrow$ & Time$\downarrow$ \\
\midrule
1280  & 21.33 & 66.65 & 5.35 & \textbf{0.35s} \\
2560  & 23.72 & 83.25 & 2.19 & 0.46s \\
5120  & 29.16 & 88.72 & 1.60 & 0.90s \\
10240 & 38.75 & \textbf{89.53} & \textbf{1.56} & 2.34s \\
\bottomrule
\end{tabular}
}
\end{table}
\vspace{-6pt}

%% file: content/5_Conclusion.tex
\section{Conclusion}

We presented SARe++, an appearance-aware and reward-optimized framework for 3D fragment reassembly.
SARe++ addresses the underuse of surface appearance cues through geometry-preserving texture augmentation and query-aligned geometry-texture conditioning, and reduces the mismatch between flow-matching training and final assembly quality through Reassembly Reinforcement Fine-Tuning.
Experiments show that SARe-Tex improves over geometry-only and texture-aware baselines, while RRF consistently benefits multiple flow-based reassembly backbones.
Together, the results demonstrate that input-side appearance cues and output-side assembly feedback provide complementary signals for more accurate and structurally plausible fragment reassembly.

%% file: content/6_Gallery.tex
\begin{figure*}[p]
  \centering

  \includegraphics[width=0.99\textwidth,height=0.43\textheight,keepaspectratio]{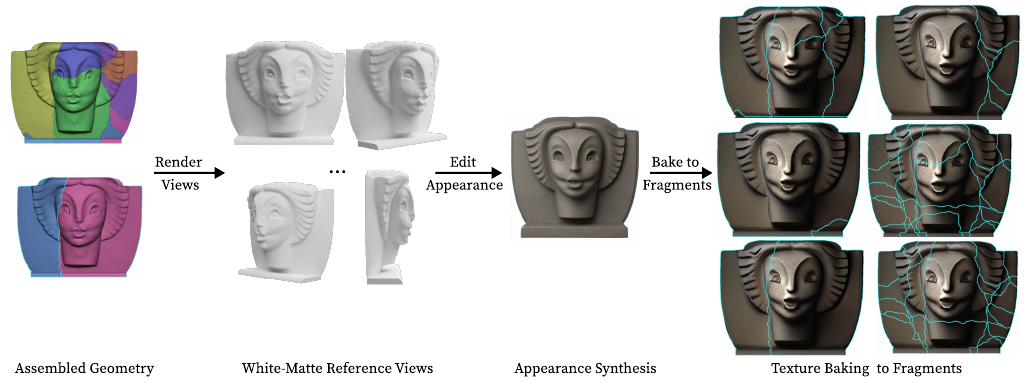}
  \caption{
  Geometry-preserving texture augmentation pipeline. 
  }
  \label{fig:data_pipeline}

  \vspace{0.04\textheight}

  \includegraphics[width=0.99\textwidth,height=0.63\textheight,keepaspectratio]{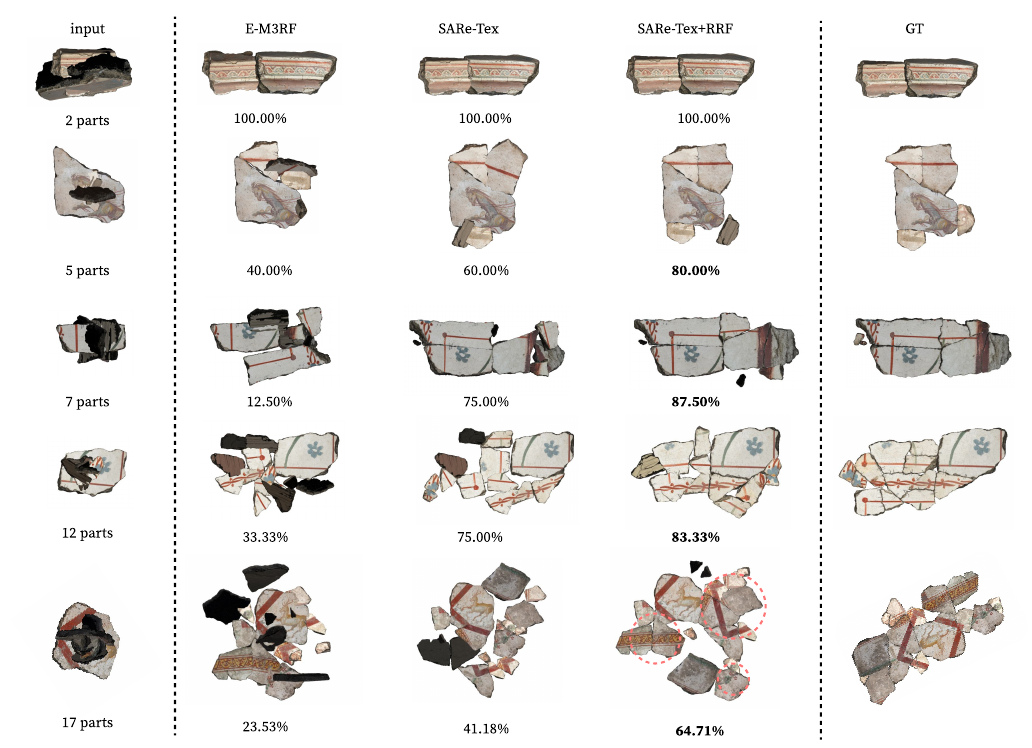}
\caption{
Qualitative comparison on RePAIR. 
Compared with the multimodal baseline E-M3RF, SARe-Tex better exploits texture cues, and SARe-Tex+RRF further improves assembly consistency under increasing fragment counts.
}
  \label{fig:repair_gallery}
\end{figure*}

\clearpage
\begin{figure*}[p]
  \centering
  \includegraphics[width=0.99\textwidth,keepaspectratio]{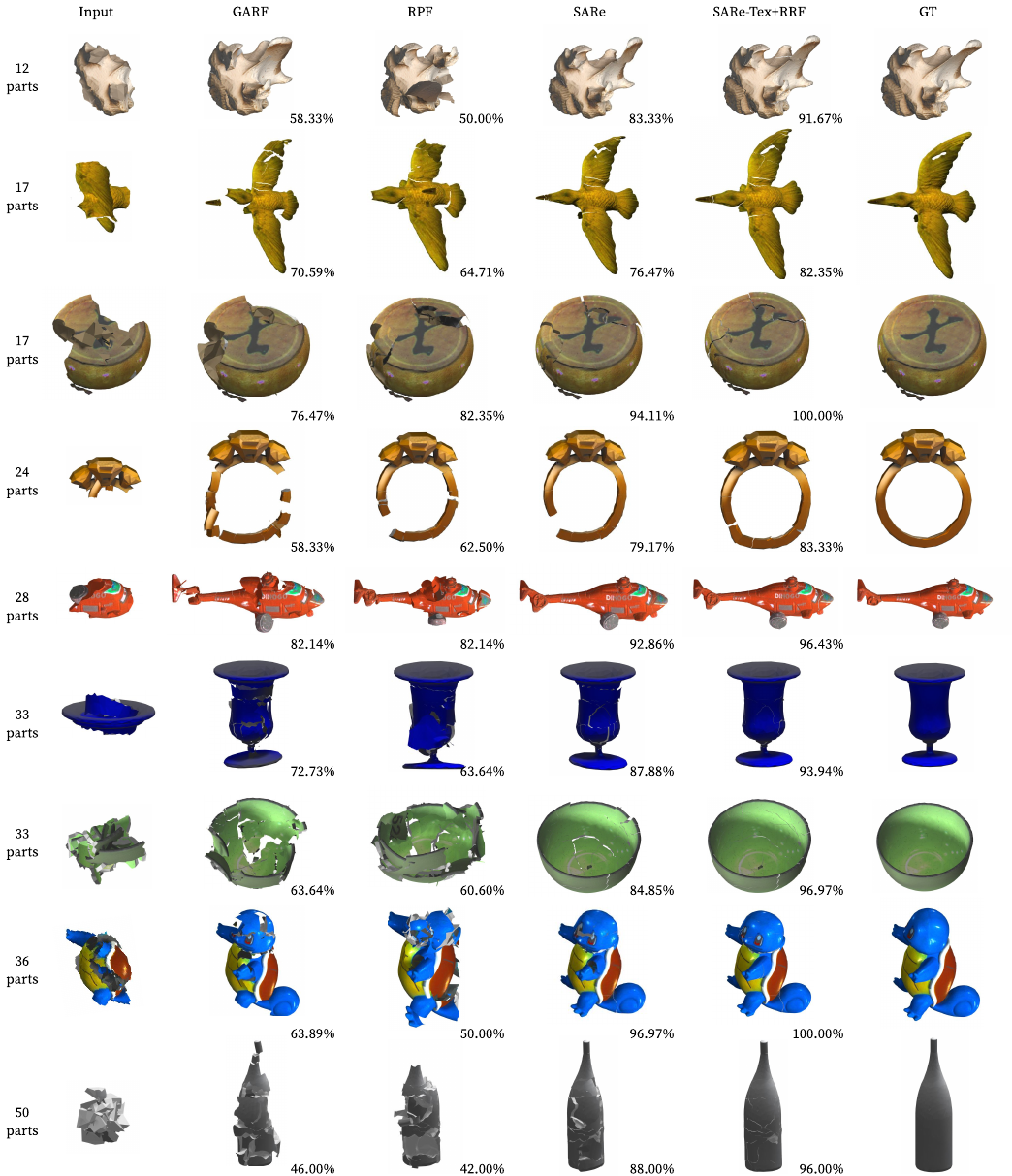}
\caption{
Qualitative comparison across Breaking Bad, OmniObject3D, and FRACTURA. 
SARe-Tex+RRF produces more complete and structurally consistent assemblies than GARF, RPF, and SARe, especially for large-fragment cases.
}
  \label{fig:gallery_all}
\end{figure*}
\clearpage